\documentclass[10pt,final]{ieeeconf}
\usepackage{booktabs,multirow,stfloats}
\usepackage[protrusion=true,expansion=true]{microtype}
\usepackage{CJKutf8}
\newcommand{\jp}[1]{{\begin{CJK*}{UTF8}{min}#1\end{CJK*}}}
\pdftrailerid{}
\makeatletter
\Hy@bookmarkstrue
\makeatother
\usepackage{bookmark}
\bookmarksetup{numbered,open,openlevel=0}
\hypersetup{hidelinks}
\newcommand{\FigRef}[1]{\mbox{Fig.~\ref{fig:#1}}}
\newcommand{\TabRef}[1]{\mbox{Table~\ref{tab:#1}}}
\newcommand{\EqRef}[1]{\mbox{Eq.~\eqref{eq:#1}}}
\newcommand{\PanelRef}[2]{\mbox{\FigRef{#1}(#2)}}
\newcommand{\SubTabRef}[2]{\mbox{\TabRef{#1}(#2)}}

\DeclareMathOperator{\softplus}{softplus}

\DeclareMathSizes{8.4}{8}{6}{5}
\newcommand{\PanelTableWidth}{.975\linewidth}
\newcommand{\PanelTableStyle}{%
  \centering\normalfont\fontsize{8.4}{9.8}\selectfont
  \setlength{\tabcolsep}{0pt}%
  \setlength{\heavyrulewidth}{.78pt}%
  \setlength{\lightrulewidth}{.34pt}%
  \setlength{\cmidrulewidth}{.34pt}%
  \setlength{\aboverulesep}{1.6pt}%
  \setlength{\belowrulesep}{1.6pt}%
  \setlength{\cmidrulekern}{2.6pt}%
  \renewcommand{\arraystretch}{1.095}%
}
\newcommand{\PairHead}[1]{\multirow{2}{*}[-1.77pt]{#1}}
\newcommand{\Slot}[2]{\makebox[#1\linewidth][c]{#2}}
\newcommand{\yesbox}{\ensuremath{\checkmark}}
\newcommand{\nobox}{\textendash}

\newcommand{\PanelFigureStyle}{%
  \footnotesize
  \setlength{\tabcolsep}{3pt}%
  \setlength{\heavyrulewidth}{.66pt}%
  \setlength{\lightrulewidth}{.36pt}%
  \setlength{\cmidrulewidth}{.30pt}%
  \setlength{\aboverulesep}{1.35pt}%
  \setlength{\belowrulesep}{1.35pt}%
  \renewcommand{\arraystretch}{1.1}%
}

\newcommand{\keydash}{\textcolor[HTML]{E6193B}{\rule[.25em]{3pt}{1.15pt}\kern1.4pt\rule[.25em]{3pt}{1.15pt}\kern1.4pt\rule[.25em]{3pt}{1.15pt}}}
\newcommand{\keysolid}{\textcolor[HTML]{667788}{\rule[.25em]{11.8pt}{1.15pt}}}

\title{PanelPatch: Editing Manga Layouts through Dialogue}
\addauthor{Jiaming Liu}{1}
\addauthor{Yuze Sun}{2,3*}
\addauthor{Xuhui Li}{4,5}
\addauthor{Jun Tang}{6}
\addaffiliation{1}{College of Artificial Intelligence, Nanjing University of Aeronautics and Astronautics, Nanjing, China}
\addaffiliationbreak{2}{Department of Earth System Science, Ministry of Education Key Laboratory for Earth System Modeling,\\
 Institute for Global Change Studies, Tsinghua University, Beijing, China}
\addaffiliationbreak{3}{Huawei Technologies Co., Ltd., China}
\addaffiliationbreak{4}{University of Chinese Academy of Sciences, Beijing, China}
\addaffiliationbreak{5}{Institute of Software, Chinese Academy of Sciences, Beijing, China}
\addaffiliationbreak{6}{College of Computer Science and Technology, Nanjing University of Aeronautics and Astronautics, Nanjing 211106, China}

\makeatletter
\patchcmd{\ieeeconf@printauthors}{,\ \nobreak}{\hspace{1.8em}}{}{}
\patchcmd{\ieeeconf@printaffiliations}{\normalfont\large}{\normalfont\small}{}{}
\renewcommand{\ieeeconf@@maketitle}{%
  \centering
  {\huge\@title\par}\vskip 8pt
  \ieeeconf@printauthors
  \vskip 5pt
  \ieeeconf@printaffiliations
  \vskip 4pt
  {\small\textsuperscript{*}Corresponding author: Yuze Sun
    \enspace\href{mailto:syz23@mails.tsinghua.edu.cn}{\texttt{syz23@mails.tsinghua.edu.cn}}\par}
  \vskip 12pt}
\def\ps@preprint{%
  \let\@evenhead\@empty\let\@oddhead\@empty
  \def\@oddfoot{\hfil{\small\thepage}\hfil}%
  \let\@evenfoot\@oddfoot}
\def\ps@firstpage{%
  \ps@preprint
  \def\@oddfoot{\hfil\parbox[c]{\textwidth}{\centering\footnotesize
    This work has been submitted to the IEEE for possible publication.\\
    Copyright may be transferred without notice, after which this version may no longer be accessible.}\hfil}}
\makeatother

\begin{document}
\pagestyle{preprint}
\setcounter{topnumber}{2}\setcounter{dbltopnumber}{1}
\maketitle
\thispagestyle{firstpage}
\flushbottom\setlength{\parskip}{0pt plus .55ex}
\begin{abstract}
A manga letterer may quote a line to widen its speech balloon, then ask to move it clear of a neighbor. The quotation still identifies the same balloon, but the required move depends on its new width. When transcription fails, PanelPatch scores the quoted characters directly against candidate crops. It solves the spatial constraints and stores the new box coordinates under the same balloon ID. On 540 feasible Manga109 requests with annotated boxes, PanelPatch completed 83.33\% of edits exactly, compared with 50.74\% for greedy transcription. With Manga OCR on the same boxes, exact edit rates reached 98.52\% for PanelPatch and 97.04\% for nearest matching. On scans, the full system completed 20.00\% of edits exactly. For a move to contact, equal errors in the facing edges cancel in the displacement but persist in the returned coordinates.
\end{abstract}

\section{Introduction}
A translated line of dialogue may no longer fit its speech balloon. Manga translation systems fit text to detected regions~\cite{hinami2021translation}, but moving the words can change how readers navigate an ambiguous page~\cite{kirtley2023navigation}. To keep the lettering in place, a letterer can widen the balloon and then move it clear of its neighbor.

\begin{figure}[t]
\centering
\includegraphics[width=\columnwidth]{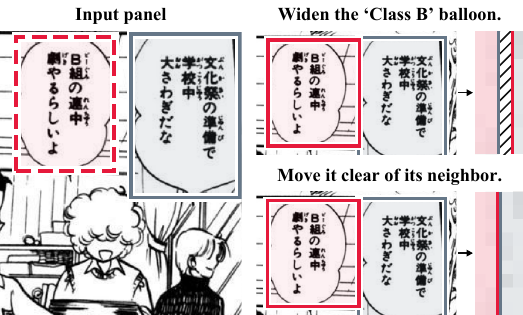}\par
\smallskip
{\footnotesize
\begin{tabular}{@{}l@{\quad}l@{}}
\textbf{Target (left)} & “I hear Class~B is putting on a play.”\\
\textbf{Neighbor (right)} & “The whole school’s busy preparing for the festival.”
\end{tabular}\par}
\caption{A one-pixel shift to the left clears the one-pixel overlap (hatched) from a 19-pixel widening. Manga109 crop courtesy of Mayumi Aida.}
\label{fig:story}
\end{figure}

In \FigRef{story}, “I hear Class~B is putting on a play” identifies a balloon with 18 pixels of clearance on its right. Widening it by that amount brings the edges into contact. After a 19-pixel increase, “Move it clear of its neighbor” \mbox{requires a one-pixel shift to the left.}

Instruction-based image editors~\cite{brooks2023pix2pix} can locate a region~\cite{park2025fore} and refer back to an earlier edit~\cite{qian2026pico}. To locate a quotation, an editor could transcribe each candidate and search for a match. An early mistake can change how the recognizer reads the rest of the line. The quotation already gives the recognizer the correct prefix at every position in the line.

\begin{figure*}[t]
\centering
\includegraphics[width=\textwidth]{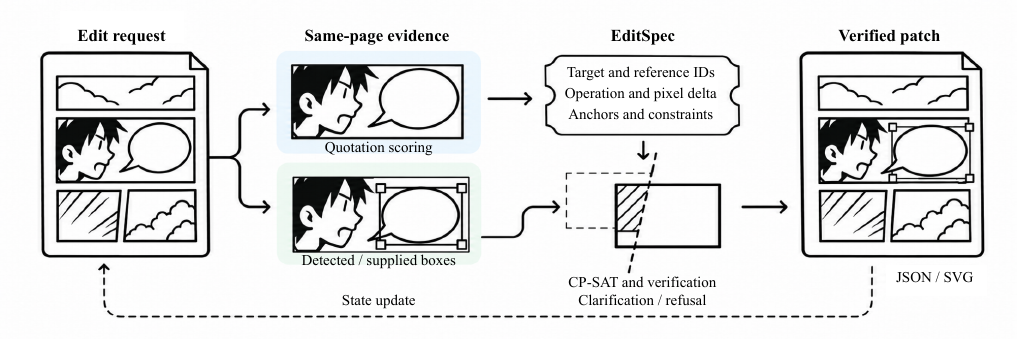}
\caption{PanelPatch links the quoted text to its balloon before the compiler translates the request into an EditSpec. Once the proposed coordinates pass verification, PanelPatch stores them under the same region ID so that the next request uses the updated box.}
\label{fig:framework}
\end{figure*}

How far can the balloon move without crossing the lettering or overlapping its neighbor? In \FigRef{story}, a small error in locating a single facing edge can hide the overlap. If both estimates shift by the same amount, the solver computes the correct displacement but returns the wrong coordinates.

We designed \textbf{PanelPatch} for editing manga layouts from quoted dialogue. For every candidate crop, the recognizer uses the same quoted prefix to score how well the visible strokes support the next character. A persistent identifier (ID) links the selected balloon to its current box. The solver computes the shortest feasible move from the coordinates left by the previous edit.
\begin{list}{\labelitemi}{\setlength{\leftmargin}{28pt}\setlength{\labelwidth}{\dimexpr\leftmargin-\labelsep\relax}}
\item We define the task of editing the same speech balloon across successive requests while keeping the lettering fixed. A resize preserves the balloon's identity but changes how far it can move around the text.
\item Conditioning each character score on the quoted prefix prevents an early decoding error from changing the context for later characters. This lets PanelPatch recover short lines that both transcripts miss.
\item For the shortest move to contact, errors in both facing edges affect the displacement. Only the error in the neighbor's edge carries over to the final position.
\end{list}\par\removelastskip

\section{Related work}
\subsection{Dialogue and balloon boundaries}
Manga109 pairs page images with region annotations~\cite{aizawa2020manga,manga2026}. Separate masks distinguish the printed characters from the balloon around them~\cite{xie2025mangaseg,manga_masks}. CoMix evaluates how well models recover page structure and link elements across the page~\cite{vivoli2024comix}.

Speaker labels~\cite{li2024dialog} and joint reasoning over text and images~\cite{li2024zero} help assign each line to a character. Transcription systems use these links to recover dialogue in reading order~\cite{sachdeva2024magi}. The same links help models narrate a scene~\cite{sachdeva2025prose} or answer questions about it~\cite{baek2026mangavqa}. When one speaker has several balloons, a quotation can identify which one to edit.

OptiComics places text inside a fixed balloon contour~\cite{bicciato2026opticomics}. When a letterer moves the balloon around fixed text, the position of the last stroke limits how far the boundary can move.

\subsection{Finding text from a quotation}
{\parfillskip=0pt plus .40\linewidth Optical character recognition (OCR) provides a searchable transcript. Tesseract~\cite{smith2007ocr} and PP-OCR~\cite{ppv5,ppv6} cover multiple scripts, while Manga OCR specializes in Japanese comics~\cite{mangaocr}. Instruction-guided recognition can also recover character counts and positions~\cite{du2025igtr}. For dialogue, the letterer's quotation supplies the character sequence in advance.\par}

Scene text retrieval directly searches images for a given string~\cite{zeng2024fdp,qin2025clip}. A query can match part of a longer line~\cite{wang2025partial}, and models can align its subwords with local visual features~\cite{guan2026bpe}. Document grounding identifies requested elements~\cite{ayyubi2025deloc,zhou2025dogr} or marks the pixels supporting an answer~\cite{venna2026m3grounder}.

An editor must link the text to its balloon. Two balloons can touch even when their text boxes are far apart.

\subsection{Local edits across revisions}
A mask~\cite{mao2024mag} or a spatial prompt~\cite{Liu_2026_CVPR} can specify where an edit should act. Layout generators encode constraints as sequences~\cite{jiang2023layoutformer}, factor graphs~\cite{dupty2024factor}, or trees~\cite{Hsu_2025_CVPR}. Representing a design as layers~\cite{Qu_2025_ICCV} or code~\cite{liu2026designascode} makes individual elements editable. Visual feedback can then help refine the placement of the text in a rendered layout~\cite{Guo_2026_CVPR}.

Changing one element can require adjustments elsewhere in a design~\cite{mondal-etal-2026-smart,yang-etal-2026-infoedit}. Multi-turn editors aim to preserve the effects of earlier instructions as the design evolves~\cite{Zhou_2025_ICCV}. Resizing a balloon changes which moves remain feasible and can even alter the direction of the shortest move.

\section{Method}
Let $B_t(i)$ denote the integer box of region $i$ after $t$ accepted edits (\FigRef{framework}). A patch updates only the target box to $B_{t+1}(i)$ under the same ID and leaves the artwork intact. A refusal or a request for clarification leaves the layout unchanged.
\subsection{Grounding the quoted dialogue}
Each document provides boxes and region types. On scans, Mask R-CNN with a MobileNetV3 backbone and a feature pyramid detects panels, balloons, text, and onomatopoeia~\cite{he2017mask,howard2019mobilenet}. We link the selected text to its balloon because gaps between text boxes can overstate the available space. In Fig.~\ref{fig:rank}, 67 pixels separate the text boxes, but only 27 separate the balloons. Widening the left balloon by 28 pixels causes overlap.

A unique exact OCR match resolves quotation $q$, while a tie calls for clarification. If no transcript matches, we use the quoted prefix $q_{<k}$ at position $k$ in place of earlier guesses. We score $q_k$ on crop $I_i$ relative~to~a~blank image $I_{\mathrm{blank}}$.
\begin{equation}\label{eq:score}
 s_{ik} = \log p(q_k \mid q_{<k}, I_i) - \log p(q_k \mid q_{<k}, I_{\mathrm{blank}}).
\end{equation}
The blank term in \EqRef{score} cancels in comparisons of mean crop scores but can affect acceptance (Appendix~\ref{sec:scoring}, Eq.~(\ref{eq:cancel})).

For uncertain matches, we expand crops by up to five pixels per side (Appendix~\ref{sec:find}, Fig.~\ref{fig:quotes}). At each position, we use the lower of the two log probabilities and their absolute difference as features. The two-view logit must reach 3.4244 and lead~any~runner-up by at least 2.00.

\subsection{Compiling edit requests}
The compiler extracts the operation, magnitude, anchor, IDs, and constraints from Japanese, Chinese, or English requests. A vision--language model (VLM) can propose the same EditSpec from a numbered page and a region table. After checking format and intent, PanelPatch asks for clarification if the request is ambiguous and \mbox{refuses infeasible edits (Fig.~\ref{fig:request}).}

For training, we pair feasible requests that differ only in their dialogue. Let $z^+$ and $z^-$ be logits at the first token where the correct and alternative IDs differ. We minimize
\begin{equation}\label{eq:pref}
 \mathcal{L}_{\mathrm{pref}}=\mathcal{L}_{\mathrm{spec}}+
 0.1\,\softplus(0.5+z^{-}-z^{+}),
\end{equation}
where $\mathcal{L}_{\mathrm{spec}}$ is field-weighted cross-entropy. Table~\ref{tab:swaps} compares \EqRef{pref} with this term alone. In both settings, we train low-rank adapters (LoRA) on Qwen3-VL-2B Instruct with frozen~vision~weights~\cite{bai2025qwen,hu2022lora}.

\subsection{Solving and verifying layout changes}
CP-SAT~\cite{perron2023cpsat} enforces the requested containment, alignment, separation, and position locks. To find the shortest move, it minimizes total absolute displacement and uses preferences to break ties between feasible moves.

Underestimating a balloon's right edge overstates the space available for widening. We use edge estimates $\hat r_v$ from two views (640 and 960 pixels), with or without an ink contour. We calibrate each set $V$ separately and require a span of at most two original pixels. For the annotated edge $r$, we set $\delta_V$ to the 99th percentile of $\max(0,r-\max_{v\in V}\hat r_v)$, weighting calibration titles equally. To widen a balloon by $\Delta w$ to the right on a page of width $W$, we require
\begin{equation}\label{eq:edge}
 \max_{v\in V}\hat r_v + \delta_V + \Delta w \le W.
\end{equation}
For a left shift, let $[\ell_b,r_b)$ span the widened balloon and let $r_j$ be the right edge of each fixed text box $j$ inside it. The nearest vertically overlapping neighbors have facing edges $r_p$ on the left and $\ell_n$ on the right, defaulting to $0$ and $W$. Since the boxes may touch, the right neighbor bounds $d$ from below, and the left neighbor and lettering bound it from above.
\begin{equation}\label{eq:shift}
 \max(0,r_b-\ell_n) \le d \le \min(\ell_b-r_p,r_b-\max_j r_j).
\end{equation}
Suppose the true and estimated minimum left shifts in \EqRef{shift} are positive and feasible with the same neighbor. Let $e_b$ and $e_n$ denote the signed errors in $r_b$ and $\ell_n$. Subtracting the detected edges gives a shift error of $e_b-e_n$. The edited right edge stops at $\ell_n+e_n$, so its error is $e_n$ (Appendix~\ref{sec:move}, Eq.~(\ref{eq:error})).

The XML-assisted narrowing variant uses annotated text boxes for reciprocal matches with detections. The ink check adds a lettering mask and requests clarification if the cut removes its last occupied column. The verifier checks all hard constraints before updating the layout.

\section{Experiments}
\subsection{Experimental setup}\label{sec:setup}
We aligned the Manga109-v2026 images with XML boxes and masks. We split 9,630 pages by title, excluding prior volumes of held-out series. Templates in three languages generated 18,520 requests and reference EditSpecs (Appendix~\ref{sec:data}, Table~\ref{tab:split}).

Across 648 pages from 11 titles, the test set contains 480 grounding or association requests, 540 feasible edits, 120 infeasible edits, and 120 ambiguous requests. Documents provide annotated boxes. For scans, we trained the detector for eight epochs. Qwen3-4B~\cite{qwen3text} received boxes and Tesseract transcripts, whereas Qwen3-VL received the same inputs and the numbered scan. We standardized the ranker features and gave the target and its alternatives equal total weight ($C=0.5$).

\begin{table}[t]
\centering
\begin{minipage}{\PanelTableWidth}
\caption{Ground counts correct responses to 480 grounding or association requests. Exact, Rate, and False refer to 540 feasible edits.}
\label{tab:main}
\PanelTableStyle
\begin{tabular}{@{}cccccc@{}}
\toprule
\Slot{.118}{\PairHead{Input}} & \Slot{.354}{\PairHead{Method}} & \Slot{.144}{\PairHead{Ground $\uparrow$}} & \multicolumn{3}{c}{Feasible edits}\\
\cmidrule(lr){4-6}
 & & & \Slot{.128}{Exact $\uparrow$} & \Slot{.128}{Rate (\%)} & \Slot{.128}{False $\downarrow$}\\
\midrule
\multirow{9}{*}[-1pt]{Scan} & Qwen3-4B & 12 & 0 & 0.00 & 0\\
 & Qwen3-VL-2B & 0 & 0 & 0.00 & 0\\
 & Qwen3-VL-2B + LoRA & 10 & 0 & 0.00 & 0\\
 & Tesseract + compiler & 105 & 0 & 0.00 & 15\\
 & Reread + agreement & 159 & 5 & 0.93 & 40\\
\addlinespace[2pt]
 & Quote score (640 px) & 207 & 8 & 1.48 & 89\\
 & Score + agreement & 207 & 8 & 1.48 & 55\\
 & PanelPatch (960 px) & 207 & 10 & 1.85 & 88\\
 & \textbf{PanelPatch (full)} & \textbf{310} & \textbf{108} & \textbf{20.00} & 25\\
\midrule
\multirow{6}{*}[-1pt]{Doc.} & Tesseract + compiler & 105 & 10 & 1.85 & 0\\
 & Reread & 159 & 49 & 9.07 & 0\\
 & Greedy transcription & 357 & 274 & 50.74 & 0\\
\addlinespace[2pt]
 & Score (tight crop) & 436 & 410 & 75.93 & 0\\
 & Score (dual crop) & 458 & 438 & 81.11 & 0\\
 & \textbf{PanelPatch (selective)} & \textbf{470} & \textbf{450} & \textbf{83.33} & 0\\
\bottomrule
\end{tabular}
\end{minipage}
\end{table}

Ground requires the correct IDs and a complete, verified EditSpec. The Exact column counts edits matching the intended target and all expected coordinates. False counts approved mismatches. A sequence succeeds only if every step is exact.

\subsection{What does the quotation add?}\label{sec:completion}
{\parfillskip=0pt plus .40\linewidth With annotated boxes, PanelPatch produced more exact edits than greedy transcription (\TabRef{main}). Expanding the crop only for uncertain matches improved accuracy and took less time than scoring both views for every candidate.\par}

\begin{table}[!b]
\centering
\begin{minipage}{\PanelTableWidth}
\caption{Nearest matching and quote scoring on annotated boxes. Target counts correct selections, and False counts incorrect approvals.}
\label{tab:readers}
\PanelTableStyle
\begin{tabular}{@{}cccccc@{}}
\toprule
\Slot{.302}{\PairHead{OCR reader}} & \Slot{.154}{\PairHead{Match}} & \multicolumn{2}{c}{Default ($n=540$)} & \multicolumn{2}{c}{40\% ($n=216$)}\\
\cmidrule(lr){3-4}\cmidrule(lr){5-6}
 & & \Slot{.136}{Exact $\uparrow$} & \Slot{.136}{False $\downarrow$} & \Slot{.136}{Target $\uparrow$} & \Slot{.136}{Exact $\uparrow$}\\
\midrule
\multirow{2}{*}{PP-OCRv5 Mobile} & Nearest & 165 & 77 & 171 & 164\\
 & Ours & \textbf{390} & \textbf{0} & \textbf{216} & \textbf{216}\\
\addlinespace[2pt]
\multirow{2}{*}{PP-OCRv5 Server} & Nearest & 207 & 75 & 195 & 191\\
 & Ours & \textbf{410} & \textbf{0} & \textbf{216} & \textbf{216}\\
\addlinespace[2pt]
\multirow{2}{*}{PP-OCRv6 Small} & Nearest & 212 & 81 & 204 & 199\\
 & Ours & \textbf{433} & \textbf{0} & \textbf{216} & \textbf{216}\\
\addlinespace[2pt]
\multirow{2}{*}{PP-OCRv6 Medium} & Nearest & 219 & 70 & 203 & 200\\
 & Ours & \textbf{432} & \textbf{0} & \textbf{216} & \textbf{216}\\
\midrule
\multirow{2}{*}{Manga OCR} & Nearest & 524 & 11 & 216 & 216\\
 & Ours & \textbf{532} & \textbf{5} & 216 & 216\\
\bottomrule
\end{tabular}
\end{minipage}
\end{table}

We read two crops for each of 10,089 annotated regions and rotated tall crops for PP-OCR (\TabRef{readers}). Nearest matching divides the Levenshtein distance by the length of the longer string and requires~a~unique minimum below one.

Quote scoring increased exact edit rates and reduced false approvals for all four PP-OCR readers. With Manga OCR, scoring yielded eight more exact edits than the nearest matching baseline. On page 055 of \emph{Memory Seijin}, the normalized quotation consists of six dots and a Japanese full stop. One transcript drops the last two characters, while another replaces them, leaving the two closest candidates tied at $2/7$.

\begin{figure}[!b]
\centering
\begin{minipage}{\PanelTableWidth}
\includegraphics[width=\linewidth]{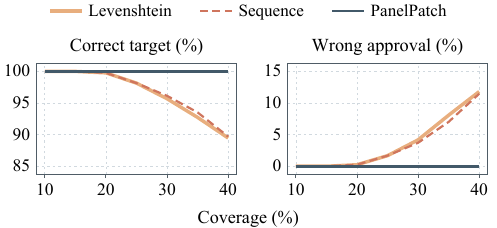}
\caption{Rates of correct targets and false approvals averaged over four PP-OCR readers. Levenshtein denotes the nearest matching baseline.}
\label{fig:evidence}
\end{minipage}
\end{figure}

We took unique matches first and ranked the rest by score and margin. At 40\% coverage with Manga OCR, both methods completed every selected edit. With PP-OCR, nearest matching admitted more errors as coverage rose (\FigRef{evidence}).

\subsection{Where does visual evidence help?}
Extending a quotation from four to eight characters lost more unique hits than it recovered (Appendix~\ref{sec:prefix}, Fig.~\ref{fig:prefix}). Each line in the ranking experiment identified a single annotated region on the page but matched neither OCR transcript.

\begin{table}[!t]
\centering
\begin{minipage}{\PanelTableWidth}
\caption{First choices on 421 lines missed by OCR. Accepted counts correct visual matches that passed both thresholds.}
\label{tab:paired}
\PanelTableStyle
\renewcommand{\arraystretch}{1.217}
\begin{tabular}{@{}ccccccc@{}}
\toprule
\Slot{.109}{\PairHead{Chars.}} & \Slot{.1}{\PairHead{Lines}} & \multicolumn{4}{c}{Correct first choice} & \Slot{.17}{\PairHead{Accepted}}\\
\cmidrule(lr){3-6}
 & & \Slot{.107}{Both} & \Slot{.175}{Visual only} & \Slot{.196}{Nearest only} & \Slot{.143}{Neither} & \\
\midrule
1--3 & 26 & 16 & 7 & 1 & 2 & 1\\
4--7 & 79 & 57 & 16 & 0 & 6 & 20\\
8--15 & 134 & 127 & 5 & 1 & 1 & 55\\
16+ & 182 & 180 & 2 & 0 & 0 & 170\\
\midrule
\textbf{All} & \textbf{421} & \textbf{380} & \textbf{30} & \textbf{2} & \textbf{9} & \textbf{246}\\
\bottomrule
\end{tabular}
\end{minipage}
\end{table}

With the same recognizer and candidate crops, quote scoring ranked the target first on 410 of 421 lines missed by OCR, compared with 382 for nearest matching (\TabRef{paired}). A missing character can leave two transcripts tied even when its strokes distinguish the target in the image.

Lines shorter than eight characters accounted for most of the gain in correct first choices. Among the 26 lines of one to three characters, the ranker placed 23 targets first, but only one correct match passed both thresholds (Appendix~\ref{sec:rank}, Fig.~\ref{fig:rank}).

Zero-shot Qwen3-VL selected the correct target for 48 of the 480 grounding and association requests (\TabRef{main}). It also chose the right operation in 45 cases. Of these, 35 required no reference, yet the model supplied at least one reference for every such request (Appendix~\ref{sec:rank}).

The three scan variants with 207 correct grounding responses in \TabRef{main} share Tesseract transcripts, crop scores, and EditSpecs. They use detected boxes without XML or annotated lettering masks. The 960-pixel variant falls back to the 640-pixel box if no refinement matches. The agreement check requires identical boxes from two of the three sources (640 pixels, 960 pixels, and the ink contour). At 640 pixels, the check blocked 34 false approvals. The exact count stayed at eight, but only six requests succeeded in both settings.

\par
\subsection{Which boundary determines the error?}\label{sec:boxes}
Even with the right target, a resize adds the requested increment to an estimated edge. A move to contact depends on both facing edges (\EqRef{shift}). For 68 scan requests (\TabRef{boxes}), we kept transcripts and proposals constant. We replaced detected boxes with annotations for the target, its reference regions, or both.

\begin{table}[!t]
\centering
\begin{minipage}{\PanelTableWidth}
\caption{Replacing detected boxes (--) with annotations ($\checkmark$) on 68 feasible requests. Pass counts proposals that satisfy all pixel and motion checks.}
\label{tab:boxes}
\PanelTableStyle
\renewcommand{\arraystretch}{1.14}
\begin{tabular}{@{}cccccc@{}}
\toprule
\Slot{.258}{\PairHead{Proposal}} & \multicolumn{2}{c}{Annotated boxes} & \multicolumn{3}{c}{Outcomes}\\
\cmidrule(lr){2-3}\cmidrule(lr){4-6}
 & \Slot{.147}{Target} & \Slot{.163}{Reference} & \Slot{.144}{Exact $\uparrow$} & \Slot{.144}{False $\downarrow$} & \Slot{.144}{Pass $\uparrow$}\\
\midrule
\multirow{4}{*}{Compiler} & \nobox & \nobox & 18 & 23 & 50\\
 & \yesbox & \nobox & 48 & 12 & 58\\
 & \nobox & \yesbox & 18 & 18 & 56\\
 & \yesbox & \yesbox & \textbf{54} & \textbf{7} & \textbf{64}\\
\midrule
\multirow{4}{*}{Zero-shot VLM} & \nobox & \nobox & 9 & 25 & 37\\
 & \yesbox & \nobox & 32 & 6 & 42\\
 & \nobox & \yesbox & 9 & 21 & 40\\
 & \yesbox & \yesbox & \textbf{36} & \textbf{3} & \textbf{46}\\
\midrule
\multirow{4}{*}{VLM + LoRA} & \nobox & \nobox & 14 & 28 & 45\\
 & \yesbox & \nobox & 44 & 12 & 53\\
 & \nobox & \yesbox & 14 & 24 & 49\\
 & \yesbox & \yesbox & \textbf{49} & \textbf{6} & \textbf{58}\\
\bottomrule
\end{tabular}
\end{minipage}
\end{table}

Correcting the target increased the exact count for all three methods. Correcting only the references reduced false approvals but left that count unchanged. With detected boxes, 18 compiler edits matched exactly and 41 matched within one pixel per edge. Both criteria require the correct target ID (Appendix~\ref{sec:move}).

For the 960-pixel variant in \TabRef{main}, target correction raised the exact count from 10 to 77 on 540 requests. Reference correction alone left it at 10. Correcting both yielded 86, with most of the additional gains on moves (Table~\ref{tab:scanboxes}).

Pass checks displacement, alignment, page and panel bounds, overlap, and retention of ink darker than 128. A box can pass yet leave a gap where the request specifies contact. If approved, it counts as False even though the lettering is intact.

\begin{figure}[!b]
\centering
\begin{minipage}{\PanelTableWidth}
\includegraphics[width=\linewidth]{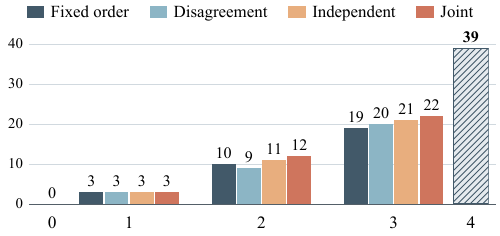}
\caption{Exact edits on 166 requests as we supply more annotated target edges. All policies share the zero- and four-edge conditions.}
\label{fig:edge-ablation}
\end{minipage}
\end{figure}

The four policies in \FigRef{edge-ablation} select edges by fixed order, disagreement between views, predicted edge error, or predicted box recovery. We trained the two predictors on 397 text boxes from 16 training titles. Adding the last edge yielded a larger gain than switching policies for \mbox{the first three edges.}

\begin{figure*}[t]
\centering
\begin{minipage}{.99\textwidth}
\centering
\includegraphics[width=\linewidth]{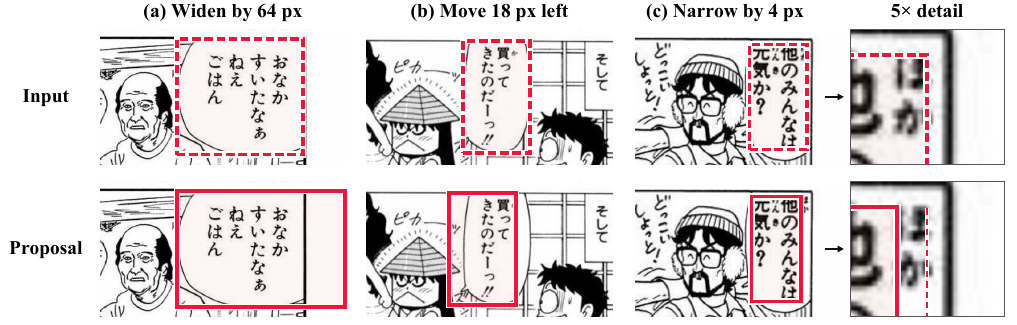}\par
{\footnotesize
\noindent\hbox to \linewidth{%
\hskip.04508\linewidth\makebox[0pt]{\textbf{Dialogue}}%
\hskip.17418\linewidth\makebox[0pt]{“I’m hungry. Can we eat?”}%
\hskip.26230\linewidth\makebox[0pt]{“I bought it!”}%
\hskip.23156\linewidth\makebox[0pt]{“How’s everyone else?”}\hfil}\par}
\end{minipage}
\caption{Box overlays on the original artwork show detections (dashed) and proposals (solid) for (a)~widening near the page edge, (b)~moving around fixed text, and (c)~narrowing. The inset in (c) shows a clipped stroke. Manga109 crops courtesy of Nobuyuki Hori~(a), Tadashi Sato~(b), and Motoei Shinzawa~(c).}
\label{fig:patch}
\end{figure*}

\par
\subsection{Page boundaries and lettering}
Paired requests placed the widened edge two pixels inside or beyond the page (\PanelRef{patch}{a}). With the calibrated margin in \EqRef{edge}, the verifier approved none of the 44 infeasible test requests. Of the 44 feasible widenings, 12 were exact with the margin and 19 without it (\SubTabRef{geom}{a}).

\begin{table}[!b]
\centering
\begin{minipage}{\PanelTableWidth}
\caption{Each split contains 44 pairs for widening, and False counts approvals of infeasible requests. Narrowing covers 127 feasible and 39 infeasible requests. We tested each trim on the same 88 lettering masks.}
\label{tab:geom}
\PanelTableStyle
\renewcommand{\arraystretch}{1.137}
\begin{tabular}{@{}ccccc@{}}
\toprule
\Slot{.404}{\PairHead{\textbf{(a) Widening}}} & \multicolumn{2}{c}{Validation} & \multicolumn{2}{c}{Test}\\
\cmidrule(lr){2-3}\cmidrule(lr){4-5}
 & \Slot{.149}{Exact $\uparrow$} & \Slot{.149}{False $\downarrow$} & \Slot{.149}{Exact $\uparrow$} & \Slot{.149}{False $\downarrow$}\\
\midrule
Pixel refinement & 3 & 5 & 6 & 1\\
Dual-view agreement & 3 & 2 & 6 & 0\\
Dual view + contour & 3 & 0 & 5 & 0\\
PanelPatch verifier & \textbf{9} & \textbf{0} & \textbf{12} & \textbf{0}\\
\end{tabular}\par\vspace{3.2pt}
\begin{tabular}{@{}ccccc@{}}
\midrule
\Slot{.404}{\textbf{(b) Narrowing}} & \Slot{.149}{Exact} & \Slot{.149}{Intact} & \Slot{.149}{Clipped} & \Slot{.149}{Refused}\\
\midrule
Calibrated scan box & 1 & 1 & 0 & 19\\
XML-assisted box & 75 & 44 & 31 & 21\\
XML + ink check & 44 & 44 & 0 & 21\\
\end{tabular}\par\vspace{3.2pt}
\begin{tabular}{@{}ccccc@{}}
\midrule
\Slot{.404}{\textbf{(c) Right trim}} & \Slot{.149}{1 px} & \Slot{.149}{4 px} & \Slot{.149}{8 px} & \Slot{.149}{12 px}\\
\midrule
All ink retained & 79 & 73 & 36 & 0\\
At least 99\% retained & 85 & 77 & 70 & 2\\
\bottomrule
\end{tabular}
\end{minipage}
\end{table}

For narrowing, matching detected text boxes to XML annotations improved geometric accuracy (\SubTabRef{geom}{b}). The position of the last ink column determines whether an exact cut preserves the lettering. The verifier accepted every lossless match and asked for clarification on the remaining exact cuts. Refused counts correct rejections of infeasible cuts.

The cut in \PanelRef{patch}{c} clips a stroke. Its tip occupies so few pixels that the fraction of ink retained can hide the damage (\SubTabRef{geom}{c}). Counting ink column by column reveals the same effect in a phonetic guide (Appendix~\ref{sec:ink}, Eq.~(\ref{eq:mask}), and Fig.~\ref{fig:mask}). In \PanelRef{patch}{b}, the last stroke of the fixed lettering likewise limits how far the balloon can move around the text.

\par
\subsection{What changes after a resize?}
The second request in \FigRef{story} needs the widened \emph{Class B} box. We fixed the initial IDs and EditSpecs for all 56 two-step sequences (\SubTabRef{reuse}{a}). The original box hid the overlap, and removing the ID made the new box inaccessible. With the updated box, both edits were exact in all 56 document sequences and 18 scan sequences (Appendix~\ref{sec:widen}, Eq.~(\ref{eq:minshift})).

\begin{table}[!b]
\centering
\begin{minipage}{\PanelTableWidth}
\caption{Layout reuse on 56 sequences covering 52 edits. Moved counts nonzero second moves. We vary the base increase $\Delta w$ by one pixel in each direction and report the initial gap $g$ in pixels.}
\label{tab:reuse}
\PanelTableStyle
\renewcommand{\arraystretch}{1.225}
\begin{tabular}{@{}ccccc@{}}
\toprule
\Slot{.19}{\PairHead{\textbf{(a) Input}}} & \Slot{.248}{\PairHead{Layout}} & \multicolumn{3}{c}{Sequences ($n=56$)}\\
\cmidrule(lr){3-5}
 & & \Slot{.182}{First exact} & \Slot{.19}{Moved} & \Slot{.19}{Both exact}\\
\midrule
\multirow{3}{*}{Document} & Original & 56 & 0 & 0\\
 & Updated & 56 & 56 & \textbf{56}\\
 & ID removed & 56 & 0 & 0\\
\midrule
\multirow{2}{*}{Scan} & Original & 30 & 8 & 0\\
 & Updated & 30 & 26 & \textbf{18}\\
\end{tabular}\par\vspace{3.2pt}
\begin{tabular}{@{}cccccc@{}}
\midrule
\Slot{.218}{\PairHead{\textbf{(b) Neighbors}}} & \Slot{.108}{\PairHead{Edits}} & \Slot{.112}{\PairHead{Base}} & \multicolumn{3}{c}{Move by width increase}\\
\cmidrule(lr){4-6}
 & & & \Slot{.182}{$\Delta w-1$} & \Slot{.19}{$\Delta w$} & \Slot{.19}{$\Delta w+1$}\\
\midrule
One & 50 & $g+1$ & None & Left 1 & Left 2\\
\midrule
\multirow{2}{*}{Two} & 1 & 34 & Left 11 & Left 12 & Up 12\\
 & 1 & 21 & Left 8 & Down 9 & Down 9\\
\bottomrule
\end{tabular}
\end{minipage}
\end{table}

When PanelPatch inferred both IDs, it completed 24 of 56 sequences with document boxes and 12 of 56 on 960-pixel scans (Table~\ref{tab:moves}). Each second request quoted the target again. The 20 independently written tasks also included repeated dialogue and references to earlier edits (Appendix~\ref{sec:turn}).

With one neighbor, each extra pixel of overlap increased the left shift by a pixel (\SubTabRef{reuse}{b}). In the two-neighbor example (Appendix~\ref{sec:turn}, Fig.~\ref{fig:turn}), one more pixel of width makes the upward move shorter than the leftward move. CP-SAT agreed with an exhaustive search of feasible moves at every tested width (Appendix~\ref{sec:move}, Eqs.~(\ref{eq:domain}) and~(\ref{eq:four})).

\par
\section{Discussion}
A line with several transcription errors can still be the closest match to a quotation. This helps explain the small gap between nearest matching and quote scoring with Manga OCR. On a short line, a few strokes can set one crop apart without supporting the full quotation. Most correct matches that PanelPatch withheld cleared the margin over the runner-up but fell below the logit threshold (Appendix~\ref{sec:rank}).

Suppose a scan places both facing edges in \FigRef{story} one pixel too far to the right. The errors cancel in the displacement. Applying that shift to the true box would bring the edges into contact. PanelPatch writes absolute coordinates, so its box extends one pixel past the neighbor's true edge.

When two moves tie, a one-pixel difference can change which direction the solver chooses. A letterer could compare the proposed edge with the original artwork and correct its position before the next edit uses the stored box.

\section{Conclusion}
PanelPatch uses quoted dialogue to identify a balloon and stores each revised box under its original ID. After a resize, the solver uses the new width to find the shortest feasible move. Both facing edges determine the distance to contact, but only the neighbor's edge determines where the balloon stops.

\begin{acknowledgments}
This work received no grant funding.
\end{acknowledgments}

\newcommand{\BIBdecl}{\addtolength{\itemsep}{.24pt}\rightskip=0pt plus 38pt\relax\parfillskip=0pt plus .10\linewidth\relax\pretolerance=300\tolerance=1500\relax}

\clearpage
\setcounter{section}{0}
\setcounter{equation}{0}
\setcounter{figure}{0}
\setcounter{table}{0}
\renewcommand{\theHsection}{app.\Alph{section}}
\renewcommand{\theHfigure}{app.\arabic{figure}}
\renewcommand{\theHtable}{app.\arabic{table}}
\renewcommand{\theHequation}{app.\arabic{equation}}
\renewcommand{\theequation}{S\arabic{equation}}
\renewcommand{\thefigure}{S\arabic{figure}}
\renewcommand{\thetable}{S\arabic{table}}
\renewcommand{\thesection}{\Alph{section}}
\renewcommand{\thesectiondis}{\Alph{section}.}

\flushbottom\setlength{\parskip}{1.7pt plus 1pt minus .4pt}\linespread{1.044}\selectfont

\setcounter{topnumber}{1}
\setcounter{dbltopnumber}{1}
\twocolumn[{
  \centering
  \phantomsection
  \pdfbookmark[0]{Appendix}{supplement}
  {\LARGE\bfseries Appendix\par}\vspace{10pt}
  \csdef{@captype}{figure}
\noindent\begin{minipage}[c]{.219\textwidth}
\centering
\includegraphics[width=\linewidth]{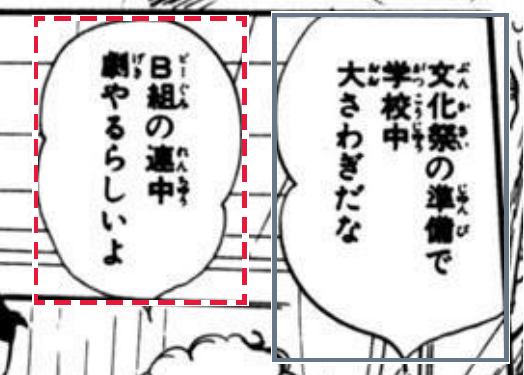}
\end{minipage}\hfill
\begin{minipage}[c]{.756\textwidth}
\centering
\PanelFigureStyle
\setlength{\fboxsep}{0pt}
\newcommand{\errglyph}[1]{\colorbox[HTML]{F8DAD5}{\strut\jp{#1}}}
\newcommand{\latinB}{\makebox[1em][c]{B}}
\renewcommand{\arraystretch}{1.19}
\begin{tabular*}{\linewidth}{@{\extracolsep{\fill}\hspace{4pt}}lcc@{\hspace{4pt}}}
\toprule
\textbf{Evidence} & \keydash\enspace\textbf{Target (left)} & \keysolid\enspace\textbf{Neighbor (right)}\\
\midrule
Quoted line & \latinB\jp{組の連中劇やるらしいよ} & \jp{文化祭の準備で学校中大さわぎだな}\\
English gloss & “I hear Class~B is putting on a play.” & “The whole school’s busy preparing for the festival.”\\
\midrule
OCR (tight) & \latinB\jp{組の}\errglyph{道}\jp{中}\errglyph{言っち}\jp{らしいよ} & \jp{文化祭の}\colorbox[HTML]{F8DAD5}{\makebox[5em][c]{\strut\jp{強の事故}}}\jp{中大さわぎだな}\\
OCR (expanded) & \errglyph{口}\jp{組の}\errglyph{君}\jp{中}\errglyph{車}\jp{やるらしいよ} & \jp{文化祭の}\errglyph{事衛}\jp{で学校中大さわぎだな}\\
\midrule
Top logit & 4.20 & 4.72\\
Logit margin & 8.42 & 9.64\\
\bottomrule
\end{tabular*}
\end{minipage}\par
\caption{The dashed box marks the \emph{Class B} balloon from Fig.~\ref{fig:story}, and the solid box marks its neighbor. Shading shows where the OCR transcripts differ from the Japanese dialogue. The margin is the difference between the two highest logits for each quotation. Manga109 artwork courtesy of Mayumi Aida.}\label{fig:quotes}\par\vspace{12pt}

}]

\section{Finding the two balloons}\label{sec:find}
In Fig.~\ref{fig:story}, the line about the Class~B play identifies the balloon to widen by 19 pixels. The line about the school festival identifies the neighbor that must stay in place.

The tight crop preserves the initial B, while the expanded crop recovers the two characters for “put on” (Fig.~\ref{fig:quotes}). Neither transcript matches the full line. Scoring the quoted characters directly on the crops with Eq.~(\ref{eq:score}) identifies the target and its neighbor among 18 regions on the page.

\section{Moving the wider balloon}\label{sec:widen}
The target spans $[285,391)$ on the horizontal axis, leaving 18 pixels before the reference at $x=409$. Adding 19 pixels to the width moves the target's right edge to $r_b=410$.

The next request retrieves the widened box by ID because the original box would hide the overlap. With the revised edge, Eq.~(\ref{eq:shift}) gives the minimum left shift
\begin{equation}\label{eq:minshift}
 d_{\min}=\max(0,r_b-\ell_n)=\max(0,410-409)=1\ \mathrm{px}.
\end{equation}
The shift in Eq.~\eqref{eq:minshift} places the 125-pixel balloon at $[284,409)$, touching its neighbor. The lettering stays at $[312,365)$, leaving 44 pixels to its right. Widening by 20 pixels requires a two-pixel shift, so the extra space opens up on the left.

\begin{figure*}[t]
\centering
\includegraphics[width=\textwidth]{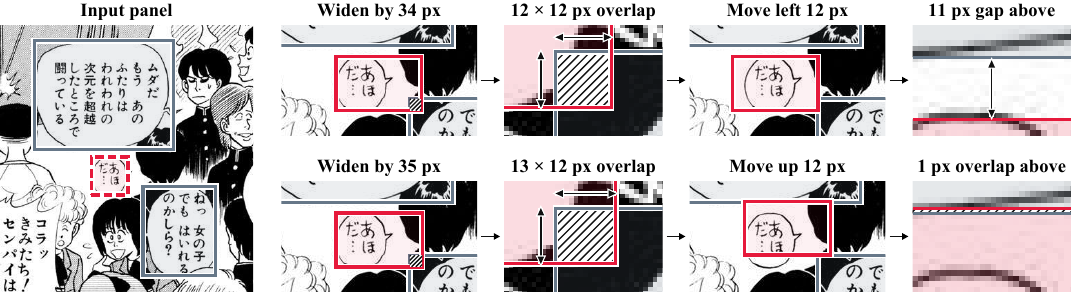}\par
\smallskip
{\footnotesize
\textbf{Upper}\enspace “It’s no use. Those two are playing in another dimension.”\qquad
\textbf{Target}\enspace “What idiots\ldots”\qquad
\textbf{Lower}\enspace “Can girls join too?”\par}
\caption{Moving left breaks the tie at 34 pixels by preserving the upper gap. At 35 pixels, moving up is shorter. Manga109 crop courtesy of Motoei Shinzawa.}
\label{fig:turn}
\end{figure*}

\begin{table}[!b]
\centering
\begin{minipage}{\PanelTableWidth}
\caption{Two-step edits with inferred IDs. Moved counts nonzero second moves, and a sequence succeeds only if both edits are exact.}
\label{tab:moves}
\PanelTableStyle
\begin{tabular}{@{}ccccc@{}}
\toprule
\Slot{.19}{\PairHead{Input}} & \Slot{.248}{\PairHead{ID source}} & \multicolumn{3}{c}{Sequences ($n=56$)}\\
\cmidrule(lr){3-5}
 & & \Slot{.182}{First exact} & \Slot{.19}{Moved} & \Slot{.19}{Both exact}\\
\midrule
Document & Detector OCR & 35 & 28 & 24\\
Scan & Full pipeline & 24 & 18 & 12\\
\bottomrule
\end{tabular}
\end{minipage}
\end{table}

\par\section{How a resize changes the next move}\label{sec:turn}
The 56 sequences in Table~\ref{tab:reuse} cover 52 edits on 51 pages. In two layouts with two neighbors, three language versions share the same boxes and EditSpecs. The second request quotes both the target and its neighbor. In Table~\ref{tab:moves}, PanelPatch infers both IDs and uses 960-pixel inputs for scans.

{\parfillskip=0pt plus .40\linewidth Quote scoring raised the number of complete document sequences from 11 to 24. On scans, crop expansion located 40 neighbors instead of 26 and raised completions from 6 to 12.\par}

PanelPatch completed 12 of the 20 independently written tasks and executed 48 of their 60 steps correctly. Rereading raised completions from 10 to 22 on a separate set of 56 sequences. Across 50 cross-panel pairs, correct alignments rose from 2 to 11 and correct refusals from 18 to 30.

Widening by 34 pixels leaves a square overlap (Fig.~\ref{fig:turn}). A 12-pixel shift left or up clears the lower balloon. Moving up would overlap the upper balloon by one pixel, so the preference for separation breaks the tie in favor of moving left.

One extra pixel of width raises the required left shift to 13 pixels. Moving up still takes 12 pixels, so the solver chooses the shorter move despite the overlap with the upper balloon.

\begin{table}[!b]
\centering
\begin{minipage}{\PanelTableWidth}
\caption{Manga109 pages and editing requests by split.}
\label{tab:split}
\PanelTableStyle
\begin{tabular}{@{}cccc@{}}
\toprule
\Slot{.428}{\textbf{Source data}} & \Slot{.18}{Train} & \Slot{.212}{Validation} & \Slot{.18}{Test}\\
\midrule
Titles & 82 & 11 & 11\\
Aligned pages & 7,660 & 1,001 & 969\\
Pages with requests & 6,201 & 652 & 648\\
\midrule
\textbf{Request type} & Train & Validation & Test\\
\midrule
Region selection & 4,000 & 360 & 360\\
Text--balloon association & 3,200 & 120 & 120\\
EditSpec compilation & 4,000 & 240 & 240\\
Minimum displacement & 2,400 & 240 & 240\\
Constraint reasoning & 2,400 & 300 & 300\\
\midrule
\textbf{Total requests} & \textbf{16,000} & \textbf{1,260} & \textbf{1,260}\\
\bottomrule
\end{tabular}
\end{minipage}
\end{table}

\section{Requests and decision criteria}\label{sec:data}
The 9,630 pages in Table~\ref{tab:split} contain 98,447 panels, 121,781 balloons, 151,282 text regions, and 54,430 sound effects (Section~\ref{sec:setup}). The validation and test splits each have 420 requests per language (Japanese, Chinese, and English).

The 540 feasible edits on 362 test pages comprise 240 minimum moves and 300 resizes (240 compilation and 60 reasoning requests). Ambiguity concerns position in 98 cases and repeated quotations in the other 22.

\begin{figure}[!htb]
\centering
\includegraphics[width=\linewidth]{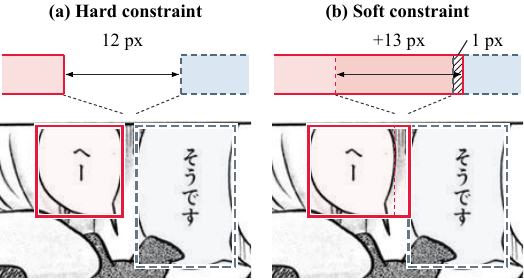}\par
\caption{Widening “Oh, I see.” (left) would overlap “That’s right.” by one pixel (hatched). Separation is a requirement in (a) and only a preference in (b). Red dashes mark the old edge. Manga109 crop courtesy of Keiko Fukuyama.}\label{fig:request}
\end{figure}

In \emph{Tapkun no Tanteisitsu} (p.~069), “if possible” lets the balloon widen by 13 pixels across a 12-pixel gap (Fig.~\ref{fig:request}).

We tested 60 such pairs on 51 pages, 20 per language. Across the full test set with document boxes, PanelPatch refused 108 of 120 infeasible requests and flagged 108 of 120 ambiguous ones. On scans, it refused 96 and flagged 102.

\begin{figure}[!t]
\centering
\includegraphics[width=\linewidth]{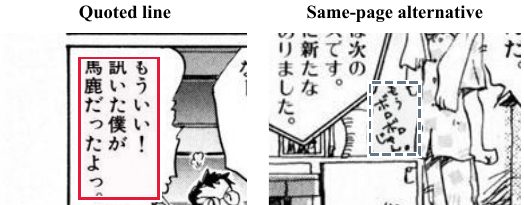}\par
\smallskip
{\footnotesize
\makebox[.484\linewidth]{“Enough! I was a fool to ask.”}\hfill
\makebox[.484\linewidth]{“It’s already falling apart.”}\par}
\vspace{4pt}
{\PanelFigureStyle
\setlength{\fboxsep}{1.0pt}%
\begin{tabular*}{\linewidth}{@{\extracolsep{\fill}\hspace{6pt}}ccc@{\hspace{6pt}}}
\toprule
First 8 characters & OCR (tight) & OCR (expanded)\\
\midrule
\jp{もういい！}\colorbox[HTML]{D4E3F5}{\jp{訊}}\jp{いた}&
\jp{もういい！}\colorbox[HTML]{F6CFCB}{\jp{取}}\jp{いた}&
\jp{もういい！}\colorbox[HTML]{F6CFCB}{\jp{訳}}\jp{いた}\\
\bottomrule
\end{tabular*}\par}
\smallskip
\includegraphics[width=\linewidth]{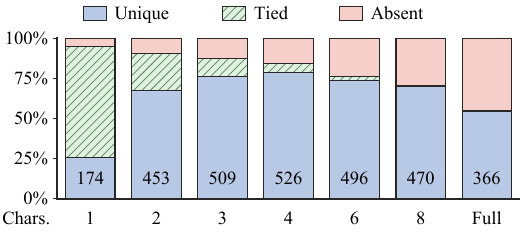}
\caption{The two OCR errors (red) replace “ask” (blue) in the left line. Bars summarize 670 lines. Manga109 crops courtesy of Hotaru Umino.}\label{fig:prefix}
\end{figure}

\section{Quotation length and matching}\label{sec:prefix}
Two lines in \emph{Memory Seijin} (p.~012) begin with the same two characters (Fig.~\ref{fig:prefix}). The first four identify the left line. Neither OCR view matches all eight because both misread the sixth.

Of 1,051 lines counted once per page, 22 had multiple matches. Among 1,029 unique lines, 670 had at least eight characters and two views (409 pages, 11 test titles).

After NFKC normalization and whitespace removal, a hit selects only the target. A tie includes it alongside rivals, and a miss excludes it. Full uses the whole line.

{\parfillskip=0pt plus .40\linewidth Extending the prefix from four to eight characters resolved 27 ties but lost 83 unique hits.\par}

\begin{figure*}[t]
\centering
\begin{minipage}[c]{\columnwidth}
\centering
\includegraphics[width=\linewidth]{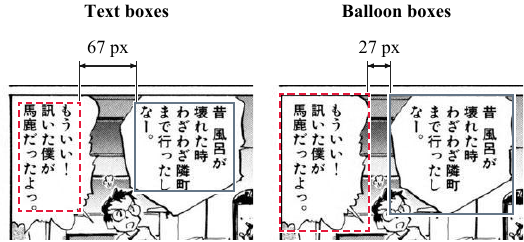}\par
\vspace{4pt}
\PanelFigureStyle
\renewcommand{\arraystretch}{1.1}
\setlength{\tabcolsep}{1.7pt}
\begin{tabular*}{\linewidth}{@{\extracolsep{\fill}\hspace{2pt}}lcccc@{\hspace{2pt}}}
\toprule
\textbf{English gloss} & \keydash\enspace\textbf{Left} & \keysolid\enspace\textbf{Right} & \textbf{Runner-up} & \textbf{Margin}\\
\midrule
“Enough! I was a fool to ask.” & \hphantom{$-$}\textbf{4.78} & $-6.56$ & $-1.51$ & 6.29\\[1.2pt]
\begin{tabular}[c]{@{}l@{}}“When our bath broke, we\\went to the next town.”\end{tabular} & $-6.04$ & \hphantom{$-$}\textbf{4.72} & $-2.60$ & 7.32\\
\bottomrule
\end{tabular*}
\end{minipage}\hfill
\begin{minipage}[c]{\columnwidth}
\centering
\includegraphics[width=\linewidth]{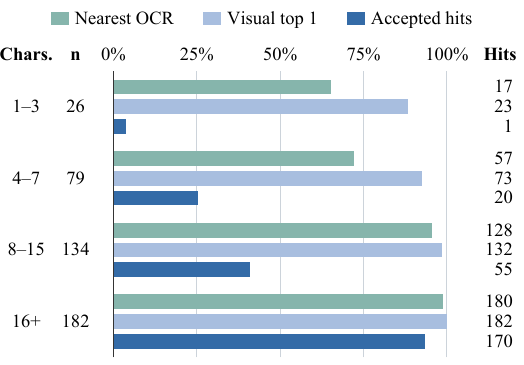}
\end{minipage}
\caption{Each quotation selects a different balloon among 30 regions (left, highest logits in bold). The bars compare correct first choices with accepted matches by line length (right). Manga109 artwork from \emph{Memory Seijin}, courtesy of Hotaru Umino.}\label{fig:rank}
\end{figure*}

\section{Scoring the quoted characters}\label{sec:scoring}
Greedy decoding uses the misread sixth character to predict the seventh (Fig.~\ref{fig:prefix}). PanelPatch uses the quoted prefix.

We fit grayscale crops to white $128\times128$ squares at a fixed aspect ratio. Expansion adds up to five pixels per side. For next-character prediction, we train with AdamW and keep the model with the lowest validation loss.

For a normalized quotation of length $L$ (1--64), let $K$ index in-vocabulary characters. We require $|K|\ge\min(3,L)$ and $f=|K|/L\ge0.75$. For $k\in K$, denote the log probabilities of $q_k$ on tight, expanded, and blank images by $a_{ik},b_{ik},c_k$. Here $s_{ik}=a_{ik}-c_k$, and bars denote means over $K$.

For a fixed quotation, Eq.~(\ref{eq:score}) gives
\begin{equation}\label{eq:cancel}
 \bar s_i-\bar s_j=(\bar a_i-\bar c)-(\bar a_j-\bar c)
 =\bar a_i-\bar a_j .
\end{equation}
The blank term still affects acceptance. Tight-crop features are $\bar a_i$, $\bar s_i$, $D(\bar a_i)$, and $f\log(1+L)$, where $D(u_i)=u_i-\operatorname{median}_j u_j$ centers scores on the page median.

For paired views, let $m_{ik}=\min(a_{ik},b_{ik})$ and $g_{ik}=m_{ik}-c_k$. We add $\bar b_i$, $\bar m_i$, $\bar g_i$, $D(\bar m_i)$, $f$, the fraction of $K$ with $g_{ik}>0.5$, the lower quartile of $g_{ik}$, and the mean of $|a_{ik}-b_{ik}|$.

We standardize features with training means and standard deviations (floor $10^{-6}$) and fit separate logistic models ($C=0.5$) for tight and paired crops. The target takes half the weight. Rivals split the rest, or all of it when no target exists.

We maximize correct matches on reserved training titles with no false matches. The paired model requires a logit of at least 3.4244 and a lead of at least 2.00.

Expanding 3,300 crops as needed over 1,260 requests cut the mean time from 2.40 to 1.90 seconds per request.

\setlength{\parskip}{2.7pt plus 4.9pt minus .6pt}
\section{Ranking and acceptance}\label{sec:rank}
Fig.~\ref{fig:rank} shows correct matches despite OCR errors in the characters for “ask” and “next town.” The text spans $[124,194)$ and $[261,374)$ are 67 pixels apart. Widening by 28 pixels makes the balloons at $[114,216)$ and $[243,385)$ overlap.

Table~\ref{tab:paired} spans 294 pages with 4--38 regions each (median 21). Nearest matching takes the smaller of the two distances.

On 30 lines, quote scoring alone ranked the correct target first. Nearest matching selected a different region on 14 of these lines and returned no match on the other 16.

Short lines accounted for 22 of the 28 net gains. Of 247 accepted matches, 246 were correct (21 of 96 correct first choices below eight characters and 225 of 314 longer ones).

{\parfillskip=0pt plus .40\linewidth Among the 164 correct choices we withheld, 147 cleared the margin but~missed the logit threshold.\par}

With equal weight per title, quote scoring gained 6.31 percentage points over nearest matching on OCR misses (95\% CI $[3.74,8.99]$). For exact document edits, the gain over greedy transcription was 30.70 points (95\% CI $[23.47,38.01]$). Both intervals use a paired bootstrap over 11 titles.

\pagebreak[3]
In one four-pixel resize (Table~\ref{tab:readers}), the nearest matching baseline found the 13-character reference despite five Manga OCR errors. For the three-character target, it chose a rival sharing only the last character. The target led by 6.52 under two-view scoring, but its logit of 1.24 fell below 3.4244.

On 176 scan requests, replacing indexed OCR with quote scoring raised correct selections from 11 to 85 and exact edits from 3 to 36. False approvals rose from 5 to 10.

\begin{table}[!t]
\centering
\begin{minipage}{\PanelTableWidth}
\caption{We counted correct targets and quotation pairs on documents (Dev) and scans (Test), with one pair per page. The +Pref. variant adds a preference loss to supervised fine-tuning (SFT).}
\label{tab:swaps}
\PanelTableStyle
\begin{tabular}{@{}ccccccccc@{}}
\toprule
\Slot{.118}{\PairHead{Split}} & \Slot{.111}{\PairHead{Train}} & \Slot{.103}{\PairHead{Seed}} & \multicolumn{3}{c}{Targets} & \multicolumn{3}{c}{Pairs}\\
\cmidrule(lr){4-6}\cmidrule(lr){7-9}
 & & & \Slot{.098}{$n$} & \Slot{.104}{SFT} & \Slot{.132}{+Pref.} & \Slot{.098}{$n$} & \Slot{.104}{SFT} & \Slot{.132}{+Pref.}\\
\midrule
\multirow{2}{*}{Dev} & \multirow{2}{*}{240} & 42 & 80 & 65 & \textbf{72} & 40 & 25 & \textbf{32}\\
 & & 43 & 80 & 66 & \textbf{71} & 40 & 26 & \textbf{31}\\
\midrule
\multirow{3}{*}[-1.77pt]{Test} & \multirow{2}{*}{240} & 42 & 88 & 20 & \textbf{28} & 44 & 3 & \textbf{7}\\
 & & 43 & 88 & 17 & \textbf{26} & 44 & 3 & \textbf{7}\\
\cmidrule(lr){2-9}
 & 512 & 42 & 176 & 50 & \textbf{62} & 88 & 8 & \textbf{15}\\
\bottomrule
\end{tabular}
\end{minipage}
\end{table}

Each pair in Table~\ref{tab:swaps} requires two distinct targets. Training took 15 updates for 240 requests and 32 for 512.

In 88 separate trials, the VLM made 74 correct choices with intact crops and 64 with text alone. Shuffling text pixels yielded 44 hits, close to the 45 after erasure.

Of the 45 zero-shot Qwen3-VL responses with the right target and operation (Table~\ref{tab:main}), two also matched the references. Both responses contained an error in at least one other field. With LoRA, the model found 53 targets and produced 21 correct EditSpecs, of which 10 passed verification. On 540 feasible edits, the zero-shot and adapted models chose the correct target 15 and 11 times, respectively. Neither produced a correct EditSpec for these edits.

\begin{figure}[t]
\centering
\includegraphics[width=\linewidth]{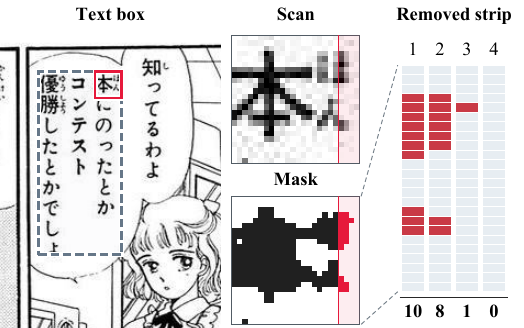}\par
\smallskip
{\footnotesize\textbf{Boxed text}\enspace “She was featured in a book and won a contest, right?”\par}
\caption{The scan and mask show the same $24\times24$ window. Red marks the 19 pixels lost from the phonetic guide for “book.” The counts below show the loss in each column. Manga109 crop courtesy of Riku Kurita.}\label{fig:mask}
\end{figure}

\par\pagebreak
\linespread{1}\selectfont\setlength{\parskip}{0pt plus 1.5pt}\section{When an exact cut clips a stroke}\label{sec:ink}
{\spaceskip=3.65pt plus 1.7pt minus 1pt On page 044 of \emph{Yumeiro Cooking}, a four-pixel cut from the right leaves the first character intact but clips its \mbox{smaller phonetic guide}~(Fig.~\ref{fig:mask}).\par}

For Table~\ref{tab:geom}(b), we trimmed four pixels from 88 boxes on 44 pages across 11 test titles. On 39 pages, we also cut both boxes by one pixel more than the narrower width. Only the wider box could fit this cut, giving 127 feasible and 39 infeasible requests. The scan pipeline returned no proposal for 56 requests. Of the 110 proposals we held fixed, 104 had reciprocal XML matches. Refusals count only if both layouts rule out the cut.

For Table~\ref{tab:geom}(c), we kept the text fixed and trimmed 1 to 12 pixels from the right edge. Let $M(x)$ count ink pixels in column $x$ of $[\ell,r)$. A~right~trim of $h$ pixels removes
\begin{equation}\label{eq:mask}
 A(h)=\sum_{x=r-h}^{r-1} M(x)
\end{equation}
ink pixels. For the last occupied column $x_\star$, Eq.~\eqref{eq:mask} gives zero loss exactly when $r-h>x_\star$, or $h\le r-1-x_\star$. In Fig.~\ref{fig:mask}, the box spans $[1243,1319)$ with $x_\star=1317$. Only column 1318 is empty at the right edge. A four-pixel cut removes $0+1+8+10=19$ of the 2,633 ink pixels, clipping a stroke \mbox{despite retaining over 99\% of the ink.}

The median lossless limit was seven pixels. Among the 75 exact cuts, 31 clipped ink (seven of 51 four-pixel cuts and all 24 on wider boxes). In Fig.~\ref{fig:patch}(c), narrowing from 53 to 49 pixels removes 52 of 1,765 ink pixels.

With motion around fixed text, exact moves rose from 0 to 12 out of 20 and exact widenings from 31 to 32 out of 40.

\begin{table}[!t]
\centering
\begin{minipage}{\PanelTableWidth}
\caption{Spec counts correct EditSpecs for PanelPatch (960 px) in Table~\ref{tab:main}. Scan uses detections, while Target and Ref.\ use annotated boxes.}
\label{tab:scanboxes}
\PanelTableStyle
\begin{tabular}{@{}ccccccc@{}}
\toprule
\Slot{.186}{\PairHead{Edit}} & \Slot{.097}{\PairHead{$n$}} & \Slot{.123}{\PairHead{Spec}} & \multicolumn{4}{c}{Exact edits by box source}\\
\cmidrule(lr){4-7}
 & & & \Slot{.120}{Scan} & \Slot{.174}{Target} & \Slot{.154}{Ref.} & \Slot{.146}{Both}\\
\midrule
Resize & 300 & 60 & 7 & 58 & 7 & 60\\
Move & 240 & 28 & 3 & 19 & 3 & 26\\
\midrule
\textbf{All} & \textbf{540} & \textbf{88} & \textbf{10} & \textbf{77} & \textbf{10} & \textbf{86}\\
\bottomrule
\end{tabular}
\end{minipage}
\end{table}
\section{Displacement and final position}\label{sec:move}
In Table~\ref{tab:scanboxes}, we fixed the 107 proposals across all 540 requests and replaced only matched boxes. References include every nontarget region in the proposal or its constraints.

\par\pagebreak After target correction, replacing reference boxes helped moves more than resizes. A width increment fixes the new edge once the target box is known. For a move to contact, the destination still depends on the neighbor's edge.

Of 85 requests, 68 were feasible (Table~\ref{tab:boxes}). For a near match, the selected ID must be correct, and each edge must lie within one pixel of its annotated position.

Let $[\ell_b,r_b)\times[t_b,b_b)$ span the widened balloon on a $W\times H$ page with the origin at the top left. Use the same notation for each fixed text box $j$. A translation keeps the balloon on the page and the text inside the balloon if and only if
\begin{equation}\label{eq:domain}
\begin{aligned}
 d_x&\in[-\ell_b,W-r_b]\cap\bigcap_j [r_j-r_b,\ell_j-\ell_b],\\
 d_y&\in[-t_b,H-b_b]\cap\bigcap_j [b_j-b_b,t_j-t_b].
\end{aligned}
\end{equation}
Positive $d_x$ points right and positive $d_y$ down. Both intervals contain zero because the original position already keeps the widened balloon on the page and all its text inside.

If the widened balloon overlaps a required neighbor $n$, four axis-aligned moves bring the edges into contact.
\begin{equation}\label{eq:four}
\begin{aligned}
 (\ell_n-r_b,0),&\quad (r_n-\ell_b,0),\\
 (0,t_n-b_b),&\quad (0,b_n-t_b).
\end{aligned}
\end{equation}
A move must at least reach contact on one axis. By Eq.~\eqref{eq:domain}, dropping perpendicular motion and stopping at contact cannot increase $|d_x|+|d_y|$. The shortest feasible move in Eq.~\eqref{eq:four} is optimal. If none fits, separation is infeasible.

Of 168 trials at three widths per sequence, 162 had unique minima. The six ties came from two layouts in three languages, at $\Delta w=34$ (Fig.~\ref{fig:turn}) or $\Delta w=21$.

The 50 single-neighbor layouts overlap by one pixel. With signed errors $e_b,e_n$ (estimated minus annotated) in the \mbox{facing edges alone, Eq.~(\ref{eq:shift}) gives}
\[
 \hat d=\max(0,1+e_b-e_n).
\]
Either $(e_b,e_n)=(-1,0)$ or $(0,1)$ hides the overlap ($\hat d=0$).

When both minimum left shifts are positive and feasible, $d=r_b-\ell_n$. The estimated final right edge $\hat r_b'$ satisfies
\begin{equation}\label{eq:error}
\begin{aligned}
 \hat d-d &= (r_b+e_b)-(\ell_n+e_n)-d = e_b-e_n,\\
 \hat r_b'-\ell_n &= r_b+e_b-\hat d-\ell_n = e_n .
\end{aligned}
\end{equation}
For $e_b=e_n=1$ in Eq.~\eqref{eq:error}, the estimated edges are 411 and 410. The shift in Eq.~\eqref{eq:minshift} still takes the true edge to 409. The patch instead records 410, one pixel past the neighbor's annotated edge. An offset of $-1$ leaves a one-pixel gap.
\end{document}